%% file: main.tex
\documentclass[11pt]{article}

\usepackage[preprint]{acl}

\usepackage{times}
\usepackage{latexsym}
\usepackage[T1]{fontenc}
\usepackage[utf8]{inputenc}
\usepackage{microtype}
\IfFileExists{inconsolata.sty}{\usepackage{inconsolata}}{}
\usepackage{graphicx}
\usepackage{amsmath}
\usepackage{amssymb}
\usepackage{booktabs}
\usepackage{multirow}
\usepackage{xcolor}
\usepackage{colortbl}
\usepackage{algorithm}
\usepackage{algpseudocode}

\title{CORE-DRAFT: Cost-Reward Modeling for Draft Length Routing in Batched Speculative Decoding}

\author{
  Zezhen Ding\thanks{Equal contribution.\quad\ensuremath{\dagger} Corresponding author.},
  Zean Han\footnotemark[1], Ruihan Lin\ensuremath{^\dagger}, Jiheng Zhang \\
  \small The Hong Kong University of Science and Technology \\
  \scriptsize
  \texttt{zdingah@connect.ust.hk}, \texttt{zhanax@connect.ust.hk},
  \texttt{rlinah@connect.ust.hk}, \texttt{jiheng@ust.hk}
}

\begin{document}
\maketitle

\begin{abstract}
\input{sections/abstract}
\end{abstract}

\input{sections/introduction}
\input{sections/related_work}
\input{sections/draft_length_routing_formulation}
\input{sections/cost_reward_estimation}
\input{sections/experiments}
\input{sections/conclusion}

\newpage
\input{sections/limitations}

\bibliography{references}

\newpage

\newpage
\appendix
\input{sections/appendix}

\end{document}

%% file: sections/abstract.tex
Autoregressive large language model decoding advances one token per target-model
step, leaving little parallel work within each request. Speculative decoding
improves utilization by drafting multiple future tokens and verifying them
together. However, the situation changes in large batches. Vanilla decoding
already provides substantial parallelism across requests. Longer drafts then add
work to the shared verification pass, while their marginal benefit becomes
smaller. This makes draft-length selection a batch-level cost-reward tradeoff
rather than an independent per-request choice. 
This work introduces \textbf{\textsc{CoRe-Draft}}, a cost-reward framework for draft
length routing in batched speculative decoding. At each verification iteration,
\textsc{CoRe-Draft} estimates the latency of each candidate batch action from
workload features, and estimates each request's expected token progress from the
draft model's token probabilities. It then solves a fractional optimization
problem that chooses draft lengths for all active requests, jointly deciding
both the size of the verification workload and its allocation across the batch.
End-to-end evaluations across multiple target models and diverse datasets show
that \textsc{CoRe-Draft} improves over a fixed 16-token draft-length policy on
average for all target models at batch size 32, with
\(12.2\%\)--\(44.6\%\) throughput gains.

%% file: sections/introduction.tex
\section{Introduction}

Speculative decoding accelerates autoregressive generation by using a draft
model to propose candidate tokens and a target model to verify them in parallel.
The method can reduce the number of expensive target-model iterations, but its
performance depends heavily on the draft length. A larger draft length lets the
target model verify more drafted tokens per iteration, but it also increases
verification workload and can waste work when the draft prefix is rejected early.

This tradeoff becomes sharper in batched serving. With a single request, a
longer draft can expose otherwise unused parallelism by verifying multiple
candidate tokens in one target pass. With many concurrent requests, vanilla
batched decoding already exposes substantial parallelism across requests. The
extra benefit from adding more draft tokens is therefore smaller, while the
verification pass remains shared because longer drafts increase the target workload
paid by the whole batch. A draft length that is beneficial in isolation can
therefore be suboptimal under high concurrency.

\begin{figure*}[t]
    \centering
    \includegraphics[width=\textwidth]{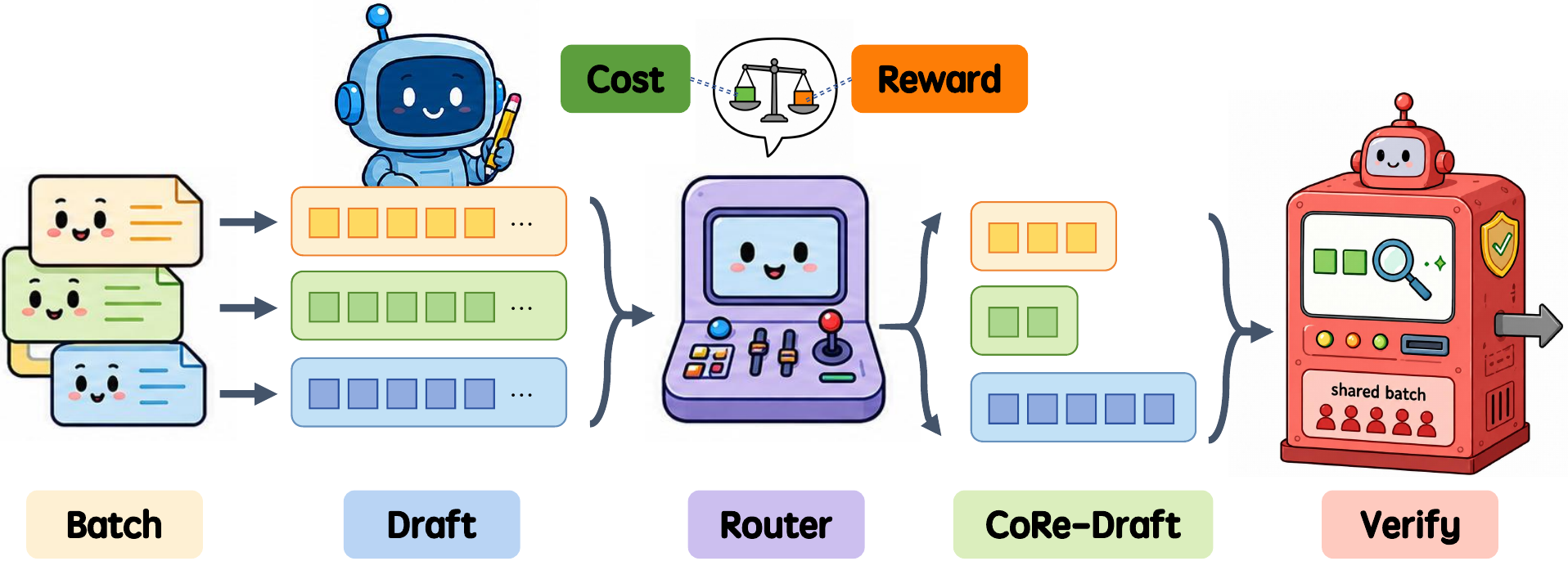}
    \caption{Overview of \textsc{CoRe-Draft} batch-level draft-length routing.}
    \label{fig:core-draft-overview}
\end{figure*}

This work asks whether a serving system should choose draft lengths dynamically
for each verification iteration. In a batched system, each request may have
different local predictability. Some requests can benefit from longer draft
lengths, while others may be better served by shorter drafts or normal decoding.
At the same time, all requests in the batch share one target verification pass.
This leads to a resource allocation problem.
Figure~\ref{fig:core-draft-overview} illustrates this batch-level routing view.
The router chooses one draft length per request while accounting for the
iteration latency induced by the shared verification workload, with the goal of
maximizing expected output tokens per unit verification time.

Recent adaptive speculative decoding methods route among drafters, speculation
lengths, or tree configurations based on online feedback
\citep{hou2025banditspec,wu2025specrouter,wang2026smart,hu2026echo}. These
methods show the value of system-aware adaptation, but they often make
per-request decisions or assume that the system has already fixed a
verification-work budget. Batched serving requires a different decision. The
router must decide not only which requests deserve more speculation, but also
how large the shared verification workload should be in the first place.

We take a deliberately local view of this problem. Rather than attempting to
optimize the entire lifetime of a serving queue, \textsc{CoRe-Draft} optimizes
one target-model verification iteration at a time. At the beginning of an
iteration, the batch membership is fixed and each request has a routing context
derived from its recent decoding state. The router chooses a draft length for
each request. These choices determine a shared verification workload and a
request-specific distribution over accepted tokens. The objective is therefore
the expected single-iteration throughput, defined as useful generated tokens
divided by the latency of that verification iteration.

Our main contributions and findings are:
\begin{itemize}
    \item We formulate \textsc{CoRe-Draft} as a cost-reward optimization problem
    for draft-length selection in batched speculative decoding, where the router
    trades off latency of the verification pass against the expected
    number of output tokens each request produces in that pass.
    \item We derive an efficient online routing algorithm for the resulting
    optimization problem that can be called at each verification iteration
    inside the serving loop.
    \item We show that, across eight datasets at batch size 32,
    \textsc{CoRe-Draft} improves over a fixed 16-token policy for all four
    target models, with \(12.2\%\)--\(44.6\%\) average gains, and stays above
    fixed policies in the batch-size sweep.
\end{itemize}

%% file: sections/related_work.tex
\section{Related Work}

\paragraph{Speculative decoding and draft mechanisms.}
Speculative decoding accelerates autoregressive generation by using a cheaper
draft mechanism to propose candidate tokens that are verified by the target
model in parallel~\citep{leviathan2023fast,chen2023speculative}; see
\citet{xia2024survey} for a survey. Later work improves the draft stage through
trained drafters~\citep{zhou2023distillspec}, auxiliary draft heads
\citep{cai2024medusa,ankner2024hydra,li2024eagle,li2024eagle2,li2025eagle3},
multi-token prediction~\citep{gloeckle2024multi}, retrieval or model-free
drafting~\citep{he2024rest,fu2024lookahead}, and block diffusion drafting with
DFlash or DDTree~\citep{chen2026dflash,ringel2026ddtree}. Diffusion language
model decoding itself is related but distinct~\citep{chen2026dmax}. DFlash is
the draft-model family used in our experiments; \textsc{CoRe-Draft} is
orthogonal to how draft tokens are generated and instead decides how many draft
tokens to verify for each request in a batch. It does not change the target-model
verification rule, so the same formulation can be used with any draft mechanism
that exposes a controllable draft length.

\paragraph{Adaptive drafter and configuration selection.}
Several recent systems adapt speculative decoding choices online. BanditSpec
casts speculative-decoding configuration selection as a multi-armed bandit over
candidate settings such as draft methods, tree structures, or speculation
lengths~\citep{hou2025banditspec}. Related work selects among drafters or
model chains~\citep{kim2026metasd,liu2026notabandit,wu2025specrouter}, adapts
tasks or draft depth~\citep{ge2025taskspec,zhang2026learningtodraft}, updates
or ensembles drafters online~\citep{liu2023online,qian2026draftsevolve}, and
controls draft length or token selection directly
\citep{liu2024pearl,wu2025tetris,liu2025turbospec,huang2025adaspec,tang2026gelato}.
These systems typically optimize per-request choices, allocate candidates under
a preselected budget, or target serving-level goodput. We fix the draft backend
and optimize one batched verification iteration, balancing per-request reward
against the latency of the shared verification workload. This distinction is
important in continuous batching: increasing the draft length of one request may
change the target-verification cost paid by the whole batch, so the best action
cannot be selected from a request's draft confidence alone.

\paragraph{System-aware speculative decoding and serving models.}
Speculative decoding speedups depend strongly on serving load, batching, and
hardware efficiency. SpecInfer and Sequoia are early examples of
hardware-aware or tree-based speculative serving systems
\citep{miao2024specinfer,chen2024sequoia}, and latency modeling explains why
speedups shrink under realistic load~\citep{kong2026interpretable}. Dynamic
depth and adaptive-tree methods adjust depth, topology, or marginal expansion
costs online~\citep{brown2024ddd,wang2025opttree,liu2026talon,hong2025costawaretree,wang2026smart}.
ECHO treats high-concurrency speculative decoding as batch-level budgeted
scheduling over a super-tree~\citep{hu2026echo}, primarily reallocating a fixed
verification-token budget. \textsc{CoRe-Draft} instead uses draft length as the
routing action and predicts the latency of each batch action, so it can choose
both the verification workload size and its allocation across requests.

%% file: sections/draft_length_routing_formulation.tex
\section{Problem Formulation}

We now formalize the batch-level draft-length routing problem. At the start of a
target-model verification iteration, the batch is fixed. The router observes
each request's decoding state and chooses a draft length for each request before
the next shared target-model pass. These choices jointly determine the expected
number of output tokens and the verification latency paid by the batch.

\paragraph{Batched draft-length routing.}
Let \(B\) be the number of active requests in the batch. For request
\(i\in\{1,\ldots,B\}\), let \(n_i\) be its current KV-cache length, and let
\(u_i\) denote other observable state before routing, such as recent acceptance
history, request metadata, or router features. We write
\[
    z_i=(n_i,u_i),
    \qquad
    Z=(z_1,\ldots,z_B)
\]
for the per-request state and the full batch state.

The draft mechanism exposes a candidate continuation
\(d_i=(d_{i,1},\ldots,d_{i,x_{\max}})\) up to a maximum supported draft length
\(x_{\max}\). With a DFlash-family draft model~\citep{chen2026dflash}, the
drafter first produces this full candidate block. \textsc{CoRe-Draft} then adds
a routing step that chooses the prefix submitted to target verification, as
abstracted in Figure~\ref{fig:core-draft-overview}. This generate-then-select
workflow is practical because the diffusion-based drafter has nearly
length-insensitive latency with respect to the selected prefix length, while
drafting is substantially cheaper than target verification. Prior
high-concurrency studies likewise identify verification compute as the dominant
bottleneck in speculative serving~\citep{hu2026echo}.

After the drafter produces \(d_i\), the router observes draft-side evidence
\(\Phi_i\) associated with the full candidate block, such as token-level
probabilities assigned to the drafted tokens. This evidence is available before
routing because the full block has already been generated.
If a draft mechanism has non-negligible length-dependent latency, that latency
can be included in the cost model.

The router chooses one scalar draft-length action per request,
\[
    x_i\in\mathcal{X},\qquad x_i\le x_{\max},
\]
where \(\mathcal{X}\subseteq\{0,\ldots,x_{\max}\}\) is the set of supported
draft lengths. The action \(x_i\) is the number of draft tokens selected, so the
submitted draft prefix contains the first \(x_i\) tokens of \(d_i\). The case
\(x_i=0\) denotes normal
decoding without draft tokens. The batch action vector is
\[
    \mathbf{x}=(x_1,\ldots,x_B).
\]

\paragraph{Shared verification cost.}
Given action \(x_i\), the target pass evaluates one next-token position and the
selected draft-token positions. We denote the resulting per-request verification
length by
\[
    v_i=x_i+1,
    \qquad
    \mathbf{v}(\mathbf{x})=(v_1,\ldots,v_B).
\]
Thus \(v_i=1\) for normal decoding. For \(x_i>0\), the verifier scores the
\(x_i\) selected draft positions plus one next-token position.

Given model and hardware setting \(m\), the shared verification cost is the
iteration latency induced by this workload,
\[
    T_m(Z,\mathbf{v}(\mathbf{x})).
\]
This latency cost couples all routing decisions through the batch action vector
\(\mathbf{x}\). At high
concurrency, vanilla batching already exposes substantial parallelism across
requests, so longer drafts mainly add verification workload. The router must
therefore decide not only which requests merit longer drafts, but also how large
the shared verification workload should be.

\paragraph{Request reward.}
For request \(i\), choosing length \(x_i\) yields useful output progress. The
target pass produces the next token and may additionally accept a prefix of the
draft proposal. We write the expected progress as
\[
    R_i(x_i\mid z_i,\Phi_i).
\]
This reward is request-specific, since two requests in the same batch may have
different expected rewards for the same draft length because their contexts and
draft proposals differ.

\paragraph{Single-iteration throughput objective.}
The routing goal is to maximize expected output progress per unit verification
time in the current iteration,
\begin{equation}
    \mathbf{x}^\star
    =
    \arg\max_{\mathbf{x}\in\mathcal{X}^{B}}
    \frac{
        \sum_{i=1}^{B}R_i(x_i\mid z_i,\Phi_i)
    }{
        T_m(Z,\mathbf{v}(\mathbf{x}))
    } .
    \label{eq:throughput-objective}
\end{equation}
Here, the numerator counts how many output tokens the batch is expected to
append in this iteration, and the denominator is the time spent on the
corresponding target-model verification pass.

%% file: sections/cost_reward_estimation.tex
\section{Cost and Reward Estimation}
\label{sec:cost-reward-estimation}

The optimization in Eq.~\ref{eq:throughput-objective} requires numerical
estimates of two quantities: the iteration latency \(T_m\) induced by shared
verification workload and the request-specific output-progress reward \(R_i\).
This section gives the concrete estimators used by \textsc{CoRe-Draft}. The
empirical sections report the corresponding fits and validation plots.

\subsection{Cost Estimation}

For a batch action vector \(\mathbf{x}\), write
\(\mathbf{v}(\mathbf{x})=(v_1,\ldots,v_B)\), where \(v_i=x_i+1\) is the number of target
positions evaluated for request \(i\). We use the KV-cache lengths \(n_i\) from
the batch state and construct the following workload features:
\[
\begin{aligned}
    K(Z) &= \sum_{i=1}^{B} n_i, &
    V(\mathbf{v}) &= \sum_{i=1}^{B} v_i,\\
    C(Z,\mathbf{v}) &= \sum_{i=1}^{B} n_i v_i, &
    Q(\mathbf{v}) &= \sum_{i=1}^{B} v_i^2 .
\end{aligned}
\]
Here \(K\) is the total existing KV length, \(V\) is the number of
verification-token slots, \(C\) captures the per-request KV--verify attention interaction,
and \(Q\) captures nonlinear growth with per-request verification length.

These features are motivated by the structure of a batched Transformer
verification pass. The \(V(\mathbf{v})\) term corresponds to per-new-token dense
computation such as projections, MLPs, normalization, and output logits. The
\(C(Z,\mathbf{v})\) term captures attention from the \(v_i\) new query positions of
request \(i\) to its \(n_i\) cached KV positions. The \(Q(\mathbf{v})\) term captures
causal attention among the newly verified positions themselves, whose triangular
work grows quadratically with \(v_i\). Finally, \(K(Z)\) is a system-level
KV-cache traffic term: in modern GPU serving, cached keys and values reside in
HBM, so iteration latency can be affected by memory movement, paged-attention
indexing, and, in distributed settings, KV-related communication or
synchronization overhead.

The model is therefore not intended as an exact FLOP accounting model. It is an
interpretable latency regression whose features correspond to the main
computational and memory-traffic components of batched verification.

Our default cost model is a per-model linear estimator over these workload
features:
\begin{equation}
\begin{aligned}
    \widehat{T}_m(Z,\mathbf{v})
    &=
    \alpha_m
    +\beta^{K}_m K(Z)
    +\beta^{V}_m V(\mathbf{v}) \\
    &\quad
    +\beta^{C}_m C(Z,\mathbf{v})
    +\beta^{Q}_m Q(\mathbf{v}).
\end{aligned}
\label{eq:cost-model}
\end{equation}
The intercept \(\alpha_m\) captures fixed per-iteration overhead. The remaining
coefficients capture the marginal effects of total KV length,
verification-token slots, their per-request interaction, and the quadratic
verification term for
model/hardware setting \(m\).

Let \(\mathcal{D}_T\) contain latency measurements
\((Z^{(r)},\mathbf{v}^{(r)},t^{(r)})\) for \(r=1,\ldots,N\). Define
\[
    \eta(Z,\mathbf{v})=[1,K(Z),V(\mathbf{v}),C(Z,\mathbf{v}),Q(\mathbf{v})]^\top .
\]
We fit \(\theta_m=(\alpha_m,\beta^{K}_m,\beta^{V}_m,\beta^{C}_m,\beta^{Q}_m)\)
by ridge regression with a small \(L_2\) penalty \(\lambda_T\):
\begin{equation}
\begin{aligned}
    \widehat{\theta}_m
    =
    \arg\min_{\theta}
    \quad&
    \sum_{r=1}^{N}
        \left(
        t^{(r)}
        -\theta^\top
        \eta(Z^{(r)},\mathbf{v}^{(r)})
        \right)^2 \\
    &+\lambda_T\lVert\theta\rVert_2^2 .
\end{aligned}
    \label{eq:cost-fit}
\end{equation}
We set \(\lambda_T=10^{-6}\) in all experiments. The router uses the full feature
vector in Eq.~\ref{eq:cost-model}. Because the linear ridge model does not
constrain predictions to be positive, candidate-action latencies are floored at
a small positive constant \(\epsilon_T\) below any observed latency; below,
\(\widehat{T}_m\) denotes this calibrated positive predictor.

\subsection{Reward Estimation}

For request \(i\), let \(h_i\) be the number of draft tokens accepted from the
full candidate block made available by the drafter in one verification
iteration. If the router chooses a shorter draft length \(x\), only the first
\(x\) draft tokens are submitted, so the useful draft-token progress is clipped
at \(x\):
\[
    h_i^{(x)}=\min(h_i,x).
\]
Rather than train a separate regressor for each draft length, we estimate the
survival curve of the draft prefix from data. The reward needs the probability
\[
    s_{i,k}
    =
    P[h_i\ge k\mid z_i,\Phi_i]
\]
that the draft prefix survives through position \(k\). We estimate this survival
curve through position-wise step-survival factors
\[
    q_{i,k}
    =
    P[h_i\ge k \mid h_i\ge k-1, z_i,\Phi_i],
\]
where token \(k\) is considered only after the first \(k-1\) draft tokens have
survived. By the chain rule,
\begin{equation}
    s_{i,k}
    =
    \prod_{j=1}^{k} q_{i,j}.
    \label{eq:survival-product}
\end{equation}
Using \(\mathbb{E}[\min(h_i,x)]=\sum_{k=1}^{x}P[h_i\ge k]\), the expected
number of accepted draft tokens under action \(x\) is
\begin{equation}
    \widehat{H}_i(x)
    =
    \mathbb{E}[h_i^{(x)}\mid z_i,\Phi_i]
    =
    \sum_{k=1}^{x}
    \widehat{s}_{i,k}.
    \label{eq:expected-accepted-draft-tokens}
\end{equation}
Here \(\widehat{s}_{i,k}\) is obtained by replacing each \(q_{i,j}\) in
Eq.~\ref{eq:survival-product} with its fitted estimate.

\paragraph{Draft-confidence features.}
Suppose the draft mechanism proposes up to \(x_{\max}\) tokens and exposes the
top-1 probability \(p_{i,k}\) assigned to the selected draft token at position
\(k\). Probabilities are clipped to \([\epsilon_p,1-\epsilon_p]\) before logs are
taken. We construct a fixed feature vector \(\psi_i\) from six feature families:
\[
\begin{aligned}
    &p_{i,k},\quad
    \log p_{i,k},\quad
    \log(1-p_{i,k}),\\
    &\sum_{j=1}^{k}\log p_{i,j},\quad
    \frac{1}{k}\sum_{j=1}^{k}p_{i,j},\quad
    \min_{1\le j\le k}p_{i,j},
\end{aligned}
\]
for \(k=1,\ldots,x_{\max}\). For \(x_{\max}=16\), this gives \(16\times 6=96\)
features. The vector \(\psi_i\) is the concrete representation of the
draft-side evidence \(\Phi_i\) used by the reward estimator.

\paragraph{Step-survival model.}
For each position \(k\), we fit a logistic model
\begin{equation}
    \widehat{q}_{i,k}
    =
    \sigma(w_k^\top \psi_i+b_k),
    \label{eq:hazard-logistic}
\end{equation}
where \(\sigma(\cdot)\) is the sigmoid function. In this prediction equation,
\(i\) denotes the served request. For fitting, let \(a\) index training examples
and \(y_{a,k}=\mathbf{1}\{h_a\ge k\}\). The model for position \(k\) is trained
only on examples where \(h_a\ge k-1\), using binary cross entropy
\(\mathrm{BCE}(y,q)=-y\log q-(1-y)\log(1-q)\) and a reward-model
\(L_2\) penalty \(\lambda_R\):
\begin{equation}
\begin{aligned}
    \mathcal{L}_k
    &=
    \sum_{a:\,h_a\ge k-1}
        \mathrm{BCE}(y_{a,k},\widehat{q}_{a,k}) \\
    &\quad
    +\lambda_R \lVert w_k\rVert_2^2, \\
    (\widehat{w}_k,\widehat{b}_k)
    &=\arg\min_{w_k,b_k}\mathcal{L}_k .
\end{aligned}
\label{eq:hazard-loss}
\end{equation}

\paragraph{Reward used by routing.}
The accepted draft-token count \(h_i^{(x)}\) differs from request progress by one
token: the target verification pass produces the next target token even when no
draft token is accepted. We therefore estimate the number of useful output
tokens produced by one iteration as
\begin{equation}
\begin{aligned}
    \widehat{R}_i(x\mid z_i,\Phi_i)
    &= 1+\widehat{H}_i(x) \\
    &=
    1+
    \sum_{k=1}^{x}
    \widehat{s}_{i,k}.
\end{aligned}
    \label{eq:reward-progress}
\end{equation}
This definition treats normal decoding as the same routing action: when
\(x=0\), the summation is empty and \(\widehat{R}_i(0)=1\).

\subsection{Routing with Estimated Models}

At serving time, the router replaces the unknown cost and reward in
Eq.~\ref{eq:throughput-objective} with the fitted estimators. For compactness,
write
\[
\begin{aligned}
    \widehat{R}_i(x)
    &=\widehat{R}_i(x\mid z_i,\Phi_i),\\
    \widehat{T}(\mathbf{x})
    &=\widehat{T}_m(Z,\mathbf{v}(\mathbf{x})).
\end{aligned}
\]
The online decision is
\begin{equation}
    \widehat{\mathbf{x}}
    =
    \arg\max_{\mathbf{x}\in\mathcal{X}^{B}}
    \frac{
        \sum_{i=1}^{B}\widehat{R}_i(x_i)
    }{
        \widehat{T}(\mathbf{x})
    } .
    \label{eq:estimated-router}
\end{equation}
We solve this discrete fractional program with Dinkelbach's method
\citep{dinkelbach1967nonlinear}. For a current throughput estimate \(\rho\),
define the transformed objective
\begin{equation}
    F_\rho(\mathbf{x})
    =
    \sum_{i=1}^{B}\widehat{R}_i(x_i)
    -
    \rho\,\widehat{T}(\mathbf{x}).
    \label{eq:dinkelbach-subproblem}
\end{equation}
With the cost model in Eq.~\ref{eq:cost-model}, the Dinkelbach subproblem
separates across requests. Terms independent of \(\mathbf{x}\), such as
\(\alpha_m+\beta_m^K K(Z)\), do not affect the maximizing action. Therefore each
request only needs the action-dependent cost
\[
    \gamma_i(x)
    =
    \beta_m^V(x+1)
    +\beta_m^C n_i(x+1)
    +\beta_m^Q(x+1)^2 .
\]

\begin{algorithm}[t]
\caption{\textsc{CoRe-Draft} online draft-length routing}
\label{alg:core-draft-routing}
\begin{algorithmic}[1]
\Require Batch state \(Z=(z_1,\ldots,z_B)\) with \(z_i=(n_i,u_i)\), draft
evidence \(\{\Phi_i\}_{i=1}^{B}\), action set \(\mathcal{X}\), estimators
\(\widehat{T}_m,\widehat{R}_i\) with latency coefficients
\(\beta_m^V,\beta_m^C,\beta_m^Q\), tolerance
\(\epsilon_{\mathrm{opt}}\)
\Ensure Draft-length action \(\mathbf{x}=(x_1,\ldots,x_B)\)
\State Initialize \(\rho\gets 0\)
\Repeat
    \For{\(i=1,\ldots,B\)}
        \For{\(x\in\mathcal{X}\)}
            \State \(r_i(x)\gets \widehat{R}_i(x\mid z_i,\Phi_i)\)
            \State \(\gamma_i(x)\gets
                \beta_m^V(x+1)+\beta_m^C n_i(x+1)+\beta_m^Q(x+1)^2\)
        \EndFor
        \State \(x_i\gets
            \arg\max_{x\in\mathcal{X}}\left[r_i(x)-\rho\,\gamma_i(x)\right]\)
    \EndFor
    \State \(\mathbf{x}\gets(x_1,\ldots,x_B)\)
    \State \(G\gets
        \sum_{i=1}^{B}r_i(x_i)-\rho\,\widehat{T}_m(Z,\mathbf{v}(\mathbf{x}))\)
    \State \(\rho\gets
        \frac{\sum_{i=1}^{B}r_i(x_i)}
        {\widehat{T}_m(Z,\mathbf{v}(\mathbf{x}))}\)
\Until{\(G\le\epsilon_{\mathrm{opt}}\)}
\State \Return \(\mathbf{x}\)
\end{algorithmic}
\end{algorithm}

Algorithm~\ref{alg:core-draft-routing} summarizes the online routing
procedure. It assumes the cost model decomposes into a constant plus the
per-request terms \(\gamma_i(x)\). If a different latency model contains
cross-request action terms, the Dinkelbach outer loop is unchanged, but the
inner maximization in Eq.~\ref{eq:dinkelbach-subproblem} must be solved by a
batch-level search or dynamic program rather than by independent per-request
choices.
For a fixed \(\rho\), each request chooses
\begin{equation}
    x_i(\rho)
    =
    \arg\max_{x\in\mathcal{X}}
    \left[
        \widehat{R}_i(x)-\rho\,\gamma_i(x)
    \right].
\label{eq:per-request-dinkelbach}
\end{equation}
The ratio estimate is then updated to the throughput of the selected batch
action. The iteration stops when the Dinkelbach residual \(G\) is below
\(\epsilon_{\mathrm{opt}}=10^{-6}\). This gives an online decision cost of
\(O(I B|\mathcal{X}|)\), where \(I\) is the number of Dinkelbach iterations
(\(2\)--\(4\) in our serving traces, median 3).

%% file: sections/experiments.tex
\section{Experiments}

To evaluate \textsc{CoRe-Draft}, we conduct experiments across eight datasets,
four target models, and multiple batch sizes, comparing the online router with
normal decoding and fixed draft-length policies. The experiments examine both
the fitted cost/reward estimators and the end-to-end serving performance. They
aim to answer four questions:
\begin{itemize}
    \setlength{\itemsep}{0pt}
    \setlength{\parskip}{0pt}
    \setlength{\parsep}{0pt}
    \setlength{\topsep}{2pt}
    \item \textbf{RQ1:} How accurately do compact workload features predict
    shared verification latency?
    \item \textbf{RQ2:} Can draft-token probabilities predict the accepted
    prefix length before verification?
    \item \textbf{RQ3:} Does online draft-length routing improve end-to-end
    throughput over fixed draft-length policies?
    \item \textbf{RQ4:} Do routing gains persist across batch sizes?
\end{itemize}

\begin{table*}[t!]
    \centering
    \small
    \definecolor{tableheader}{RGB}{226,227,249}
    \definecolor{tablerow}{RGB}{232,232,232}
    \setlength{\tabcolsep}{2.5pt}
    \renewcommand{\arraystretch}{1.05}
    \newcommand{\gainup}[1]{\raisebox{-0.45ex}{\scriptsize\textcolor{blue}{\(\uparrow\)#1\%}}}
    \newcommand{\gaindown}[1]{\raisebox{-0.45ex}{\scriptsize\textcolor{red}{\(\downarrow\)#1\%}}}
    \resizebox{\textwidth}{!}{
    \begin{tabular}{llccccccccc}
    \toprule
    \multirow{2}{*}{Target model} & \multirow{2}{*}{Method}
    & \multicolumn{9}{c}{Throughput normalized by Decode (\(\uparrow\))} \\
    \cmidrule(lr){3-11}
    & & GSM8K & MATH500 & HumanEval & MBPP & Alpaca
    & Dolly & OASST1 & MT-Bench & Avg. \\
    \midrule
    \multirow{2}{*}{Llama3.1-8B}
    & Draft-16 & 1.19 & 1.16 & 1.43 & 1.58
    & 1.01 & 1.13 & 0.99 & 1.29 & 1.22 \\
    & \cellcolor{tablerow}\textsc{CoRe-Draft}
    & \cellcolor{tablerow}\textbf{1.61} \gainup{34.4}
    & \cellcolor{tablerow}\textbf{1.63} \gainup{40.7}
    & \cellcolor{tablerow}\textbf{1.92} \gainup{34.3}
    & \cellcolor{tablerow}\textbf{2.10} \gainup{33.5}
    & \cellcolor{tablerow}\textbf{1.48} \gainup{46.8}
    & \cellcolor{tablerow}\textbf{1.54} \gainup{36.0}
    & \cellcolor{tablerow}\textbf{1.37} \gainup{38.1}
    & \cellcolor{tablerow}\textbf{1.75} \gainup{35.1}
    & \cellcolor{tablerow}\textbf{1.67} \gainup{36.9} \\
    \midrule
    \multirow{2}{*}{Qwen3-4B}
    & Draft-16 & 1.71 & 1.85 & 1.49 & 1.59 & 1.37 & 1.20 & 1.17 & 1.41 & 1.47 \\
    & \cellcolor{tablerow}\textsc{CoRe-Draft}
    & \cellcolor{tablerow}\textbf{2.03} \gainup{18.5}
    & \cellcolor{tablerow}\textbf{2.13} \gainup{15.0}
    & \cellcolor{tablerow}\textbf{1.83} \gainup{23.0}
    & \cellcolor{tablerow}\textbf{1.89} \gainup{18.8}
    & \cellcolor{tablerow}\textbf{1.55} \gainup{12.7}
    & \cellcolor{tablerow}\textbf{1.46} \gainup{22.3}
    & \cellcolor{tablerow}\textbf{1.38} \gainup{18.2}
    & \cellcolor{tablerow}\textbf{1.81} \gainup{28.1}
    & \cellcolor{tablerow}\textbf{1.76} \gainup{19.6} \\
    \midrule
    \multirow{2}{*}{Qwen3-8B}
    & Draft-16 & 1.05 & 1.20 & 0.96 & 1.00 & 1.14 & 0.98 & 0.72 & 1.01 & 1.01 \\
    & \cellcolor{tablerow}\textsc{CoRe-Draft}
    & \cellcolor{tablerow}\textbf{1.56} \gainup{49.0}
    & \cellcolor{tablerow}\textbf{1.72} \gainup{43.6}
    & \cellcolor{tablerow}\textbf{1.40} \gainup{45.1}
    & \cellcolor{tablerow}\textbf{1.48} \gainup{48.5}
    & \cellcolor{tablerow}\textbf{1.48} \gainup{29.3}
    & \cellcolor{tablerow}\textbf{1.38} \gainup{40.9}
    & \cellcolor{tablerow}\textbf{1.14} \gainup{57.4}
    & \cellcolor{tablerow}\textbf{1.45} \gainup{42.8}
    & \cellcolor{tablerow}\textbf{1.45} \gainup{44.6} \\
    \midrule
    \multirow{2}{*}{\begin{tabular}[c]{@{}l@{}}Qwen3-Coder-30B\\-A3B-AWQ4\end{tabular}}
    & Draft-16 & 2.69 & \textbf{3.37} & 4.05 & 4.41 & 1.82 & 1.76 & 1.29 & 2.34 & 2.72 \\
    & \cellcolor{tablerow}\textsc{CoRe-Draft}
    & \cellcolor{tablerow}\textbf{3.28} \gainup{22.1}
    & \cellcolor{tablerow}3.34 \gaindown{0.9}
    & \cellcolor{tablerow}\textbf{4.31} \gainup{6.3}
    & \cellcolor{tablerow}\textbf{4.80} \gainup{8.9}
    & \cellcolor{tablerow}\textbf{2.27} \gainup{24.7}
    & \cellcolor{tablerow}\textbf{2.02} \gainup{15.2}
    & \cellcolor{tablerow}\textbf{1.44} \gainup{11.7}
    & \cellcolor{tablerow}\textbf{2.55} \gainup{9.2}
    & \cellcolor{tablerow}\textbf{3.00} \gainup{12.2} \\
    \bottomrule
    \end{tabular}}
    \caption{Main batch-32 comparison. Values are throughput normalized by
    Decode. Arrows show the relative change of \textsc{CoRe-Draft} over fixed
    Draft-\(L\); bold marks the better row for each target model and dataset.}
    \label{tab:e2e-b32-main}
\end{table*}


\subsection{Experimental Setup}

\paragraph{Datasets, models, and traces.}
We evaluate on reasoning datasets
GSM8K~\citep{cobbe2021training} and
MATH500~\citep{hendrycks2021measuring,lightman2024lets}, coding datasets
HumanEval~\citep{chen2021evaluating} and MBPP~\citep{austin2021program}, and
instruction/chat datasets Alpaca~\citep{taori2023alpaca},
Dolly~\citep{conover2023free}, OASST1~\citep{kopf2023openassistant}, and
MT-Bench~\citep{zheng2023judging}.
The target models are Llama3.1-8B, Qwen3-4B, Qwen3-8B, and
Qwen3-Coder-30B-A3B-AWQ4. The non-MoE target models use FP16 weights, while
Qwen3-Coder-30B-A3B-AWQ4 uses AWQ4 quantization. All experiments use
DFlash-family draft models, which propose a draft block in one
pass~\citep{chen2026dflash}. We collect
iteration-level latency and reward traces from the same serving pipeline as the
end-to-end runs, implemented with vLLM.
The computing infrastructure is summarized in
Table~\ref{tab:compute-infrastructure}. Latency traces record batch state and
measured verification time; reward traces record draft confidence and the
accepted draft prefix under deterministic seed-0 decoding.
Each training example corresponds to one verification iteration, rather than a
whole request, which matches the decision point of the router.

\paragraph{Policies and metrics.}
Decode uses no draft tokens and defines normalized throughput \(1.00\).
A fixed draft-length policy Draft-\(L\) uses one maximum draft length at every iteration; the main
batch-32 comparison uses Draft-16 for all target models. The batch-size sweep
includes \(L\in\{1,2,4,8,16\}\). \textsc{CoRe-Draft}
chooses per-request draft lengths online using the fitted latency and reward
estimators from Section~\ref{sec:cost-reward-estimation}. The online router
does not observe oracle accepted lengths; it only uses pre-verification batch
state and draft-side confidence features. We report latency MAE,
output-progress prediction \(R^2\) and correlation, and end-to-end throughput
normalized by Decode. Absolute throughput is generated output tokens per second, and the
normalized value is the policy throughput divided by Decode throughput under
the same model, dataset, and batch size. We use static batches. For throughput
evaluation, prompts are sampled from each dataset's official evaluation split
when available; for instruction/chat datasets without a held-out evaluation
split, we sample from the released prompt pool. Each speculative policy is run
for ten trials per setting, using a fixed random order with seed 0; each trial
takes the next full batch of prompts at the target batch size. Generation does
not stop on stop tokens and is capped at 2048 new tokens. Throughput is computed
only while the batch remains full. Latency and reward estimators are trained and
evaluated on disjoint iteration-level trace splits. All policies are evaluated
in the same serving pipeline with the same target model, draft model, and
decoding setting; only the draft-length selection rule changes.

\subsection{Main Results}

\paragraph{Main end-to-end comparison (RQ3).}
Table~\ref{tab:e2e-b32-main} is the end-to-end test of whether online
iteration-level routing beats a strong fixed draft length under the same
serving implementation and draft model. At batch size 32, \textsc{CoRe-Draft}
improves over fixed Draft-16 for all four target models, with average gains
ranging from \(12.2\%\) to \(44.6\%\).
This pattern matches the cost-reward view. Fixed Draft-16 can overpay
verification on requests whose drafted prefixes are unlikely to survive, while
\textsc{CoRe-Draft} assigns long drafts only when the predicted acceptance
justifies the shared cost. The gains tend to be larger when the Draft-16
baseline is weaker, suggesting avoidable verification work.

\begin{figure}[H]
    \centering
    \includegraphics[width=0.82\columnwidth]{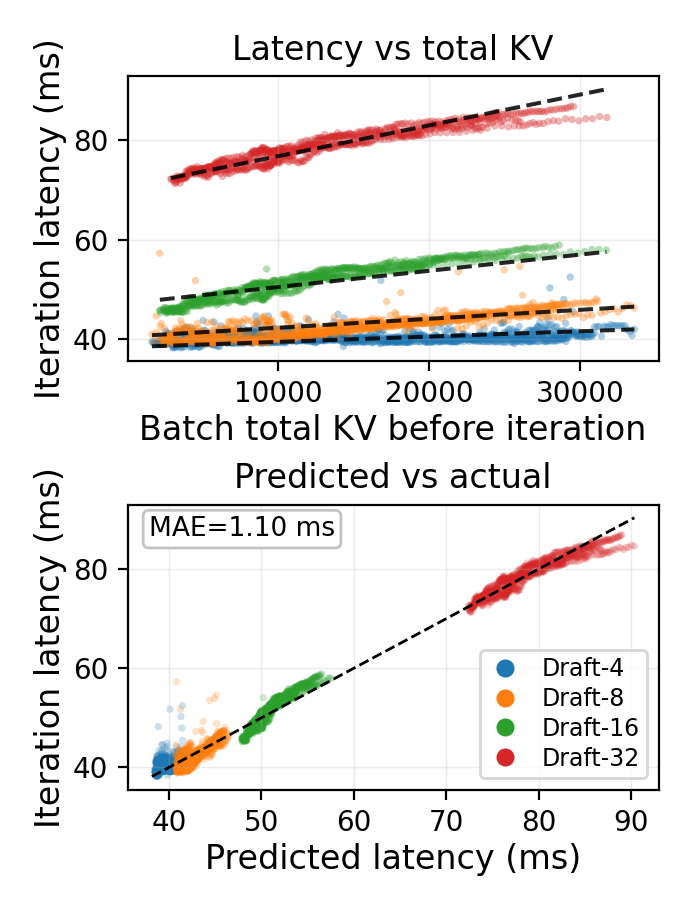}
    \caption{Iteration latency fit for Qwen3-Coder-30B-A3B-AWQ4 on GSM8K at
    batch size 32, with MAE \(1.10\) ms.}
    \label{fig:latency-fit-qwen3-coder-b32}
\end{figure}

\begin{table}[H]
    \centering
    \setlength{\tabcolsep}{3.2pt}
    \resizebox{\columnwidth}{!}{
    \begin{tabular}{lrrrrrr}
    \toprule
    Model & B=1 & B=2 & B=4 & B=8 & B=16 & B=32 \\
    \midrule
    Llama3.1-8B & 0.256 & 0.393 & 0.527 & 0.526 & 0.319 & 1.019 \\
    Qwen3-4B & 0.596 & 0.629 & 0.632 & 0.484 & 0.475 & 0.584 \\
    Qwen3-8B & 0.547 & 0.475 & 0.454 & 0.476 & 0.476 & 0.822 \\
    Qwen3-Coder-30B
    & \multirow{2}{*}{0.760}
    & \multirow{2}{*}{0.894}
    & \multirow{2}{*}{0.905}
    & \multirow{2}{*}{0.887}
    & \multirow{2}{*}{0.895}
    & \multirow{2}{*}{1.099} \\
    -A3B-AWQ4 & & & & & & \\
    \bottomrule
    \end{tabular}}
    \caption{Mean absolute error (ms) of iteration-latency prediction across
    models and batch sizes.}
    \label{tab:latency-mae}
\end{table}

\paragraph{Iteration latency modeling (RQ1).}
We test whether compact batch-state and workload features predict the
latency of one shared verification iteration. The MAE remains below
\(1.1\) ms across models and batch sizes (Table~\ref{tab:latency-mae}), and
Figure~\ref{fig:latency-fit-qwen3-coder-b32} gives a representative batch-32
fit for the largest model.
Accurate latency estimates are important because they determine the denominator
of the routing objective and whether longer drafts are worth their shared
verification cost.

\begin{figure}[H]
    \centering
    \includegraphics[width=\columnwidth]{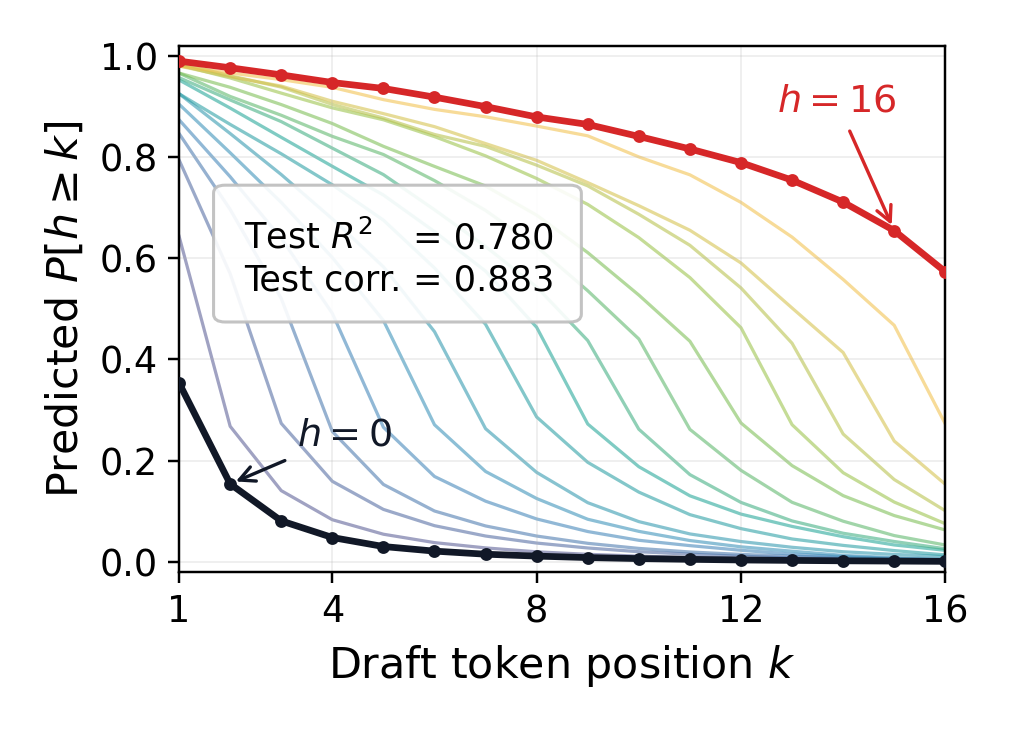}
    \caption{Predicted draft-prefix survival curves for Qwen3-Coder-30B-A3B-AWQ4
    Draft-16 traces. Lines group test rounds by true accepted length \(h\);
    annotated curves show \(h=0\) and \(h=16\).}
    \label{fig:hazard-survival-qwen3-coder}
\end{figure}

\begin{table}[H]
    \centering
    \small
    \resizebox{\columnwidth}{!}{
    \begin{tabular}{lcc}
    \toprule
    Target model & Test \(R^2\) & Test corr. \\
    \midrule
    Llama3.1-8B & 0.648 & 0.805 \\
    Qwen3-4B & 0.742 & 0.862 \\
    Qwen3-8B & 0.760 & 0.872 \\
    Qwen3-Coder-30B
    & \multirow{2}{*}{0.780}
    & \multirow{2}{*}{0.883} \\
    -A3B-AWQ4 & & \\
    \bottomrule
    \end{tabular}}
    \caption{DFlash-family accepted-prefix prediction quality for
    the main target models.}
    \label{tab:reward-prediction-main}
\end{table}

\paragraph{Accepted-prefix prediction (RQ2).}
For per-request output progress, we train a position-wise survival estimator from
draft-token probabilities and accepted-prefix traces. Table~\ref{tab:reward-prediction-main}
reports the four main target-model settings, all with test correlation above
\(0.80\). Figure~\ref{fig:hazard-survival-qwen3-coder} shows that predicted
survival curves separate by true accepted length, supporting their use as
output-progress estimates. Full results appear in
Table~\ref{tab:reward-prediction-appendix}.
Thus the estimator provides a usable pre-verification ranking signal for
deciding which requests can productively use longer prefixes.

\paragraph{Batch-size sensitivity (RQ4).}
\begin{figure}[!tb]
    \centering
    \includegraphics[width=0.86\columnwidth]{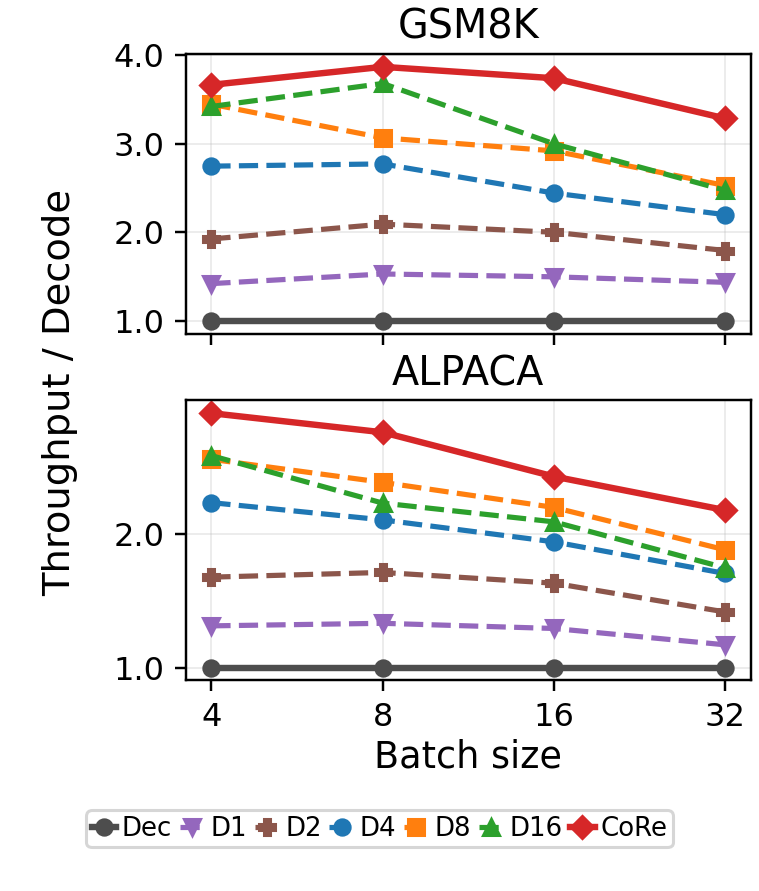}
    \caption{End-to-end throughput normalized by Decode across batch sizes on
    GSM8K and Alpaca, using Qwen3-Coder-30B-A3B-AWQ4 with a DFlash-family
    drafter. D\(L\) denotes the fixed draft-length policy Draft-\(L\).}
    \label{fig:e2e-core-routing}
\end{figure}

We also test whether routing remains effective as batch size changes.
Figure~\ref{fig:e2e-core-routing} shows that \textsc{CoRe-Draft} outperforms the
best fixed policy at every evaluated batch size, with gains of \(5.1\%\)--\(29.9\%\)
on GSM8K and \(10.5\%\)--\(15.8\%\) on Alpaca. The best fixed length changes
with dataset and batch size, while \textsc{CoRe-Draft} remains above fixed
policies by adapting the draft length to each batch.

%% file: sections/conclusion.tex
\section{Conclusion}

We introduced \textsc{CoRe-Draft}, a draft-length routing framework for batched
speculative decoding. The central observation is that draft-length decisions in
a batch are not independent. The expected tokens produced by each request must
be balanced against the latency of the shared target-verification pass.
\textsc{CoRe-Draft} captures this tradeoff with a cost-reward objective,
estimates iteration latency from compact workload features and accepted-prefix
length from draft-token probabilities, and solves the resulting fractional
program with an efficient online routing rule.

Experiments show that this iteration-level routing converts the
fitted cost and reward signals into throughput gains over fixed draft lengths
across datasets, target models, and batch sizes. The results suggest that
batched speculative decoding benefits from choosing both how much verification
work to perform and how to allocate that work across requests, rather than
relying on a fixed draft length.

%% file: sections/limitations.tex
\section{Limitations}

Our evaluation covers several target models, datasets, and batch sizes, but it
does not exhaust the range of modern serving workloads. A broader study should
include more target-model families, more draft mechanisms, and more deployment
settings, especially when batching policy, hardware, or memory pressure changes.

The implementation is built on vLLM and assumes that the main cost of increasing
draft length is the additional target-verification work. This assumption can be
less clean for target models with Mamba or other state-space layers, such as
Qwen3.5 or Qwen3.6. In such models, each speculative token may reserve a large
amount of memory beyond the standard KV cache. Fixed short draft lengths can
therefore leave more memory for serving larger batches, making comparisons with
longer or adaptive draft lengths less direct. Future evaluations should account
for this memory effect explicitly.

\textsc{CoRe-Draft} currently relies on offline-fitted latency and reward
estimators before deployment. This is useful for controlled evaluation, but it
limits plug-and-play use on a user's local serving stack. An online learning
version that updates the estimators from live serving traces would make the
router easier to deploy across models and hardware without a separate profiling
stage. Finally, the current objective optimizes one verification iteration at a
time and does not model longer-horizon queueing effects such as admission
control, request preemption, or fairness across clients.

%% file: sections/appendix.tex
\section{Additional Details}

\subsection{Notation}

Table~\ref{tab:notation} summarizes the main notation used in the formulation
and routing algorithm.

\begin{table}[H]
\centering
\scriptsize
\setlength{\tabcolsep}{3pt}
\renewcommand{\arraystretch}{1.03}
\begin{tabular}{p{0.34\columnwidth}p{0.56\columnwidth}}
\toprule
Symbol & Meaning \\
\midrule
\(B\) & Number of active requests in the current batch. \\
\(i\) & Request index within a batch. \\
\(n_i\) & Current KV-cache length of request \(i\). \\
\(u_i\) & Other observable routing state for request \(i\), such as recent acceptance history. \\
\(\begin{aligned}[t]
z_i&=(n_i,u_i),\\
Z&=(z_1,\ldots,z_B)
\end{aligned}\) & Per-request state and full batch state. \\
\midrule
\(x_{\max}\) & Maximum draft length proposed by the drafter. \\
\(\begin{aligned}[t]
d_i&=(d_{i,1},\ldots,\\
&d_{i,x_{\max}})
\end{aligned}\) & Candidate draft block for request \(i\). \\
\(\mathcal{X}\) & Supported draft-length action set, including \(0\) for normal decoding. \\
\(x_i\), \(\mathbf{x}\) & Draft length selected for request \(i\), and the batch action vector \((x_1,\ldots,x_B)\). \\
\(v_i=x_i+1\), \(\mathbf{v}(\mathbf{x})\) & Number of target positions evaluated for request \(i\), and the corresponding batch verification-length vector. \\
\midrule
\(m\) & Target-model and hardware setting. \\
\(T_m(Z,\mathbf{v})\), \(\widehat{T}_m(Z,\mathbf{v})\) & True iteration latency and its calibrated positive estimate. \\
\(\begin{aligned}[t]
K(Z),V(\mathbf{v}),\\
C(Z,\mathbf{v}),Q(\mathbf{v})
\end{aligned}\) & Workload features used by the latency model: total KV length, verification slots, KV--verify interaction, and quadratic verification length. \\
\midrule
\(\Phi_i\), \(\psi_i\) & Draft evidence for request \(i\), such as draft-token probabilities; \(\psi_i\) is the concrete feature vector used by the reward estimator. \\
\(p_{i,k}\) & Draft-side top-1 probability assigned to the proposed token at position \(k\). \\
\(h_i\), \(h_i^{(x)}\) & Number of accepted draft tokens, and the accepted count clipped at action length \(x\). \\
\(q_{i,k}\), \(s_{i,k}\) & Step-survival probability and prefix-survival probability through draft position \(k\). \\
\(H_i(x)\), \(R_i(x)\) & Expected accepted draft tokens and expected output progress under draft length \(x\), with \(R_i(x)=1+H_i(x)\). \\
\(\widehat{H}_i(x)\), \(\widehat{R}_i(x)\) & Fitted estimates of \(H_i(x)\) and \(R_i(x)\) used by the online router. \\
\midrule
\(\rho\) & Current throughput estimate in Dinkelbach's method. \\
\(\gamma_i(x)\) & Action-dependent contribution of request \(i\) to the fitted latency model. \\
\(\lambda_T\), \(\lambda_R\) & \(L_2\) regularization weights for latency and reward fitting. \\
\(\epsilon_p\), \(\epsilon_T\), \(\epsilon_{\mathrm{opt}}\) & Probability-clipping constant, latency floor, and Dinkelbach stopping tolerance. \\
\bottomrule
\end{tabular}
\caption{Notation used by \textsc{CoRe-Draft}.}
\label{tab:notation}
\end{table}

\subsection{Reward-Prediction Results}

Table~\ref{tab:reward-prediction-appendix} reports additional DFlash
draft-prefix output-progress fits, including the four target-model settings
used in the main end-to-end evaluation.

\begin{table}[t]
\centering
\small
\resizebox{\columnwidth}{!}{
\begin{tabular}{lcc}
\toprule
Target model & Test \(R^2\) & Test corr. \\
\midrule
Llama3.1-8B & 0.648 & 0.805 \\
Qwen3-4B & 0.742 & 0.862 \\
Qwen3-8B & 0.760 & 0.872 \\
Qwen3-Coder-30B
& \multirow{2}{*}{0.780}
& \multirow{2}{*}{0.883} \\
-A3B-AWQ4 & & \\
Qwen3.5-4B & 0.662 & 0.813 \\
Qwen3.5-9B & 0.712 & 0.844 \\
Qwen3.5-35B-A3B
& \multirow{2}{*}{0.618}
& \multirow{2}{*}{0.786} \\
GPTQ4 & & \\
Qwen3.6-35B-A3B
& \multirow{2}{*}{0.588}
& \multirow{2}{*}{0.767} \\
GPTQ4 & & \\
\bottomrule
\end{tabular}}
\caption{Full DFlash draft-prefix output-progress prediction results.}
\label{tab:reward-prediction-appendix}
\end{table}

\subsection{Correctness of the Dinkelbach Solver}

We show that Algorithm~\ref{alg:core-draft-routing} solves the estimated
single-iteration routing objective in Eq.~\ref{eq:estimated-router}, assuming
the inner maximization is solved exactly and
\(\widehat{T}_m(Z,\mathbf{v}(\mathbf{x}))>0\) for all
\(\mathbf{x}\in\mathcal{X}^{B}\). For compactness, define the finite action set
\(\mathcal{A}=\mathcal{X}^{B}\),
\[
    N(\mathbf{x})=\sum_{i=1}^{B}\widehat{R}_i(x_i),
    \qquad
    D(\mathbf{x})=\widehat{T}_m(Z,\mathbf{v}(\mathbf{x})).
\]
The positivity condition is enforced by the latency floor \(\epsilon_T\)
described in Section~\ref{sec:cost-reward-estimation}.
The optimal estimated throughput is
\[
    \rho^\star=\max_{\mathbf{x}\in\mathcal{A}}
    \frac{N(\mathbf{x})}{D(\mathbf{x})}.
\]
For any scalar \(\rho\), let
\[
    g(\rho)=\max_{\mathbf{x}\in\mathcal{A}}
    \left[N(\mathbf{x})-\rho D(\mathbf{x})\right].
\]
Then \(g(\rho^\star)=0\). Indeed, by the definition of \(\rho^\star\),
\(N(\mathbf{x})/D(\mathbf{x})\le\rho^\star\) for every action, so
\(N(\mathbf{x})-\rho^\star D(\mathbf{x})\le0\). An optimal action
\(\mathbf{x}^\star\) attains equality, giving \(g(\rho^\star)=0\). Conversely,
if \(g(\rho)=0\), then \(N(\mathbf{x})-\rho D(\mathbf{x})\le0\) for all actions
and equality holds for some maximizing action, so \(\rho\) equals the best
ratio. Thus the zero of \(g\) is exactly the optimizer of
Eq.~\ref{eq:estimated-router}. The same argument also gives the sign test:
\(g(\rho)>0\) iff \(\rho<\rho^\star\), and \(g(\rho)<0\) iff
\(\rho>\rho^\star\).

Dinkelbach's update chooses
\[
    \mathbf{x}^{(t)}
    \in
    \arg\max_{\mathbf{x}\in\mathcal{A}}
    \left[N(\mathbf{x})-\rho^{(t)}D(\mathbf{x})\right].
\]
With \(N_t=N(\mathbf{x}^{(t)})\) and \(D_t=D(\mathbf{x}^{(t)})\),
it then sets \(\rho^{(t+1)}=N_t/D_t\).
If \(g(\rho^{(t)})=0\), the preceding paragraph shows that
\(\mathbf{x}^{(t)}\) is ratio-optimal. Otherwise, for the usual initialization
\(\rho^{(0)}=0\), the residual is positive and
\[
    \begin{aligned}
    \rho^{(t+1)}-\rho^{(t)}
    &=
    \frac{N_t-\rho^{(t)}D_t}{D_t}\\
    &=
    \frac{g(\rho^{(t)})}{D_t}
    >0 .
    \end{aligned}
\]
The sequence of ratio estimates is therefore monotone increasing and bounded
above by \(\rho^\star\). Since \(\mathcal{A}\) is finite, the sequence can visit
only finitely many distinct ratios; hence exact inner maximization reaches the
zero residual in finitely many iterations. With tolerance
\(\epsilon_{\mathrm{opt}}\), Algorithm~\ref{alg:core-draft-routing} returns an
action whose Dinkelbach residual is at most \(\epsilon_{\mathrm{opt}}\), which
certifies the transformed objective within the chosen tolerance.

It remains to justify the per-request maximization used in
Algorithm~\ref{alg:core-draft-routing}. Under the fitted latency model in
Eq.~\ref{eq:cost-model},
\[
    D(\mathbf{x})
    =
    c(Z)+\sum_{i=1}^{B}\gamma_i(x_i),
\]
where \(c(Z)\) is independent of \(\mathbf{x}\). Therefore
\[
    \begin{aligned}
    N(\mathbf{x})-\rho D(\mathbf{x})
    &=
    -\rho c(Z)\\
    &\quad+\sum_{i=1}^{B}
    \left[\widehat{R}_i(x_i)-\rho\gamma_i(x_i)\right].
    \end{aligned}
\]
The constant term does not affect the maximizing action, and the remaining
objective separates across requests. Thus choosing each \(x_i\) by
Eq.~\ref{eq:per-request-dinkelbach} is exactly equivalent to solving the
batch-level Dinkelbach subproblem in Eq.~\ref{eq:dinkelbach-subproblem}.

\subsection{Computing Infrastructure}

Table~\ref{tab:compute-infrastructure} summarizes the hardware used for the
latency and end-to-end throughput measurements, together with the main serving
software versions.

\begin{table}[t]
\centering
\small
\setlength{\tabcolsep}{4pt}
\renewcommand{\arraystretch}{1.05}
\begin{tabular}{p{0.32\columnwidth}p{0.58\columnwidth}}
\toprule
Component & Specification \\
\midrule
CPU & AMD EPYC 7H12 64-Core Processor \\
CPU configuration & 2 sockets \(\times\) 64 cores \(\times\) 2 threads \\
Total CPU threads & 256 threads \\
CPU frequency & 1.5 GHz--2.6 GHz \\
Cache & L1d: 4 MiB (128\(\times\)); L1i: 4 MiB (128\(\times\));
L2: 64 MiB (128\(\times\)); L3: 512 MiB (32\(\times\)) \\
GPU & 1\(\times\) NVIDIA A100-SXM4-40GB \\
GPU memory & 40GB \\
System memory & 1.0 TiB RAM \\
Swap & 8.0 GiB \\
Python & 3.12.13 \\
Serving backend & vLLM 0.20.1 \\
\bottomrule
\end{tabular}
\caption{Computing infrastructure used for the main experiments.}
\label{tab:compute-infrastructure}
\end{table}

\subsection{End-to-End Repetition Statistics}

Table~\ref{tab:e2e-repeat-stats} reports the absolute throughput mean and
standard deviation for ten full-batch trials under the same seed-0 prompt order,
omitting Decode.
The table compares fixed Draft-16 with \textsc{CoRe-Draft} for all target
models.

\begin{table}[H]
\centering
\footnotesize
\setlength{\tabcolsep}{1.8pt}
\renewcommand{\arraystretch}{0.96}
\begin{tabular}{@{}lcc@{}}
\toprule
Dataset & Draft-16 & \textsc{CoRe-Draft} \\
\midrule
\multicolumn{3}{@{}l@{}}{\textbf{Llama3.1-8B}} \\
GSM8K & \(1783.4 \pm 319.5\) & \(2396.2 \pm 298.3\) \\
MATH500 & \(1727.1 \pm 198.6\) & \(2430.7 \pm 315.8\) \\
HumanEval & \(2132.0 \pm 317.9\) & \(2864.0 \pm 356.8\) \\
MBPP & \(2353.8 \pm 296.2\) & \(3141.6 \pm 350.3\) \\
Alpaca & \(1500.4 \pm 519.6\) & \(2202.8 \pm 666.2\) \\
Dolly & \(1693.7 \pm 253.2\) & \(2302.6 \pm 339.1\) \\
OASST1 & \(1481.7 \pm 212.3\) & \(2046.0 \pm 244.2\) \\
MT-Bench & \(1930.1 \pm 481.5\) & \(2607.5 \pm 558.2\) \\
\midrule
\multicolumn{3}{@{}l@{}}{\textbf{Qwen3-4B}} \\
GSM8K & \(2426.5 \pm 243.0\) & \(2875.8 \pm 237.8\) \\
MATH500 & \(2623.9 \pm 252.5\) & \(3016.5 \pm 286.0\) \\
HumanEval & \(2111.4 \pm 85.1\) & \(2597.7 \pm 142.3\) \\
MBPP & \(2259.1 \pm 203.2\) & \(2683.2 \pm 209.8\) \\
Alpaca & \(1948.3 \pm 730.6\) & \(2195.7 \pm 685.8\) \\
Dolly & \(1696.6 \pm 543.4\) & \(2074.6 \pm 682.0\) \\
OASST1 & \(1663.0 \pm 309.6\) & \(1965.6 \pm 210.5\) \\
MT-Bench & \(2005.3 \pm 326.0\) & \(2569.2 \pm 347.4\) \\
\midrule
\multicolumn{3}{@{}l@{}}{\textbf{Qwen3-8B}} \\
GSM8K & \(1515.2 \pm 196.4\) & \(2257.1 \pm 247.4\) \\
MATH500 & \(1732.2 \pm 264.4\) & \(2488.3 \pm 359.7\) \\
HumanEval & \(1391.7 \pm 83.6\) & \(2019.4 \pm 114.5\) \\
MBPP & \(1438.5 \pm 162.0\) & \(2136.5 \pm 158.8\) \\
Alpaca & \(1654.2 \pm 642.4\) & \(2138.5 \pm 531.0\) \\
Dolly & \(1418.4 \pm 535.3\) & \(1998.0 \pm 576.2\) \\
OASST1 & \(1045.7 \pm 139.6\) & \(1645.5 \pm 321.0\) \\
MT-Bench & \(1463.3 \pm 468.9\) & \(2089.6 \pm 493.6\) \\
\midrule
\multicolumn{3}{@{}l@{}}{\textbf{Qwen3-Coder-30B-A3B-AWQ4}} \\
GSM8K & \(1869.2 \pm 419.9\) & \(2282.7 \pm 370.7\) \\
MATH500 & \(2345.0 \pm 430.8\) & \(2324.8 \pm 365.3\) \\
HumanEval & \(2817.1 \pm 434.6\) & \(2995.0 \pm 481.1\) \\
MBPP & \(3064.9 \pm 397.8\) & \(3338.8 \pm 325.7\) \\
Alpaca & \(1266.6 \pm 409.6\) & \(1579.4 \pm 622.4\) \\
Dolly & \(1222.2 \pm 399.8\) & \(1408.3 \pm 391.4\) \\
OASST1 & \(898.1 \pm 201.7\) & \(1003.2 \pm 178.0\) \\
MT-Bench & \(1627.3 \pm 629.5\) & \(1777.2 \pm 664.7\) \\
\bottomrule
\end{tabular}
\caption{Absolute generated-token throughput mean \(\pm\) standard deviation
over ten randomly sampled full-batch trials for the batch-32 comparison between
fixed Draft-16 and \textsc{CoRe-Draft}. Decode throughput is omitted because it
is only used as the normalization denominator in the main table.}
\label{tab:e2e-repeat-stats}
\end{table}